\documentclass[10pt,twocolumn,letterpaper]{article}
\usepackage[pagenumbers]{cvpr} 

\usepackage{algorithm}
\usepackage{algpseudocode}
\usepackage{graphicx}
\usepackage{booktabs}
\usepackage{kotex}

\newcommand{\jh}[1]{{\color{black}#1}}

\definecolor{cvprblue}{rgb}{0.21,0.49,0.74}
\usepackage[pagebackref,breaklinks,colorlinks,allcolors=cvprblue]{hyperref}

\def\confName{CVPR}
\def\confYear{2027}

\title{Training-Free Agent-Object Interaction Video Generation via \\Target Grounding and Frequency-Selective Guidance}

\author{Jaehyun Lee \\
Seoul National University \\
Seoul, Republic of Korea \\
{\tt\small jhlee795@snu.ac.kr}
\and
Nojun Kwak\\
Seoul National University\\
Seoul, Republic of Korea\\
{\tt\small nojunk@snu.ac.kr}
}

\begin{document}
\maketitle
\begin{abstract}
Recent advances in Image-to-Video (I2V) models have expanded their applicability beyond general video generation, including \jh{agent}-object interactions directly from a single image. Using learned motion priors, these models can infer how \jh{an embodied agent} approaches and manipulates a target object without predefined trajectories. However, general I2V models struggle to identify a specific target instance from text alone. To address this, recent target-aware methods rely on costly fine-tuning on curated datasets, yet they mainly focus on locating the target and still often fail to complete the prompted actions. To bridge this gap without costly model retraining, we propose a training-free framework that guides a frozen pretrained I2V model at inference time. Specifically, we introduce Attention-Mass Guidance (AMG) to optimize early video latents and locate the intended object, while Blended Low-Pass Guidance (BLG) improves interaction motion through selective frequency blending. Extensive experiments demonstrate that our method outperforms the training-based baseline in sustained contact and manipulation while maintaining strong temporal consistency and visual quality.
\end{abstract}    
\section{Introduction}
\label{sec:intro}

\begin{figure*}[t]
  \centering
  \includegraphics[width=\textwidth]{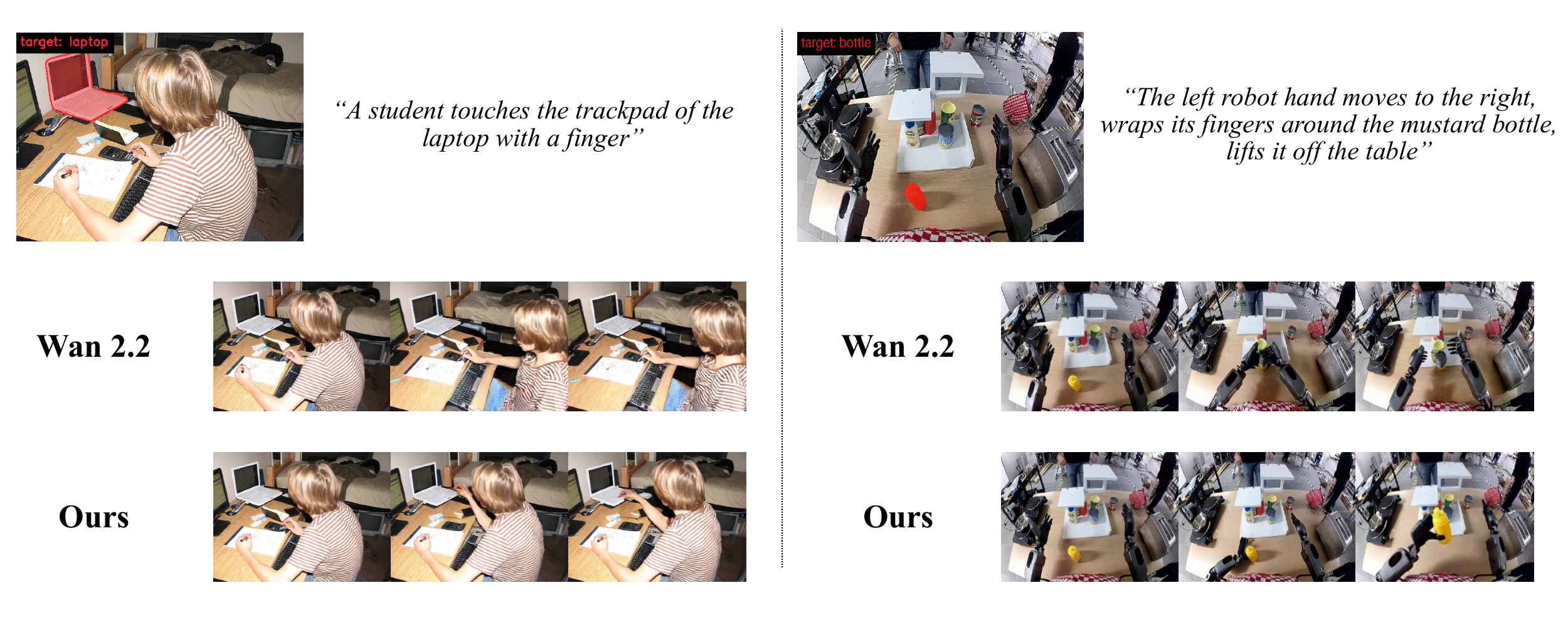}
  \caption{\textbf{Target-aware agent-object interaction generation.}
    Given an input image, a target mask (red), and an
    interaction prompt, our goal is to generate a video
    in which the agent performs the requested interaction
    with the designated object.
    We illustrate this task with human (left) and robot
    (right) agents. The base Wan 2.2-TI2V-5B model ignores the designated target
    (left) or interacts with a different object (right),
    whereas our method guides the agent to interact
    with the intended target. Input images are selected from COCO~\cite{lin2015microsoftcococommonobjects} (left) and DreamGen~\cite{jang2025dreamgenunlockinggeneralizationrobot} (right).}
  \label{fig:fig1}
\end{figure*}

Recent \textit{Image-to-Video} (I2V) models \cite{xing2023dynamicrafteranimatingopendomainimages, chen2023livephotorealimageanimation, zeng2023makepixelsdancehighdynamic, yang2024cogvideox, guo2024i2vadaptergeneralimagetovideoadapter, lin2025stivscalabletextimage, blattmann2023stablevideodiffusionscaling, kong2025hunyuanvideosystematicframeworklarge, Ma_2025_CVPR} can synthesize realistic motion from a single reference image. These advances in I2V generation have opened up applications beyond general video creation. Among these applications, recent works \cite{kim2025tavid, jin2026matrixmasktrackalignment} explore \jh{target-directed agent-object interaction generation. Specifically, this setting aims to generate a video in which an embodied agent, such as a human, an animal, or a robot,} in the input image interacts with a designated target object according to an action prompt. Unlike methods \cite{omomo, interdiff, cghoi, chois, taheri2023goalgenerating4dwholebody, wu2022sagastochasticwholebodygrasping, he2025syncdiffsynchronizedmotiondiffusion} that synthesize human and object motion directly in 3D space, this setting generates interactions in video space from a single image. The model uses its learned motion priors to infer how the \jh{agent} should approach and interact with the target, without requiring the user to specify the motion through additional signals. This capability could enable video models to serve as visual motion planners \jh{for embodied agents}, translating high-level action instructions into plausible interaction sequences.

To address this challenge, a target-aware I2V model must both identify the intended object and generate a coherent interaction sequence. Existing I2V models \cite{yang2024cogvideox, wan2025wanopenadvancedlargescale} struggle with both aspects (see Fig.~\ref{fig:fig1}): 1) text prompts alone cannot reliably distinguish a specific object instance, and 2) they often fail to generate the coherent motion needed for the \jh{agent} to approach and interact with the target. TAViD \cite{kim2025tavid} recently addresses the former limitation---the ambiguity of grounding an action to a specific object instance---by introducing a target mask and a dedicated target token, and aligning the token's attention with the specified object through task-specific LoRA \cite{hu2022lora} fine-tuning. This explicit grounding enables the model to direct the requested action toward the designated object without requiring additional motion signals, such as predefined motion trajectories. However, TAViD requires both a curated interaction dataset and a model-specific fine-tuning process, making the approach particularly costly. Moreover, it primarily determines \textit{where} the action should be directed, while leaving \textit{how} the \jh{agent} approaches, contacts, and manipulates the target to the underlying I2V model. Consequently, a gap remains between grounding the intended target and realizing a coherent interaction with it. 

We address these limitations with a training-free framework that jointly controls target grounding and facilitates interaction motion through attention- and frequency-guided sampling, while keeping the pretrained I2V model frozen. Rather than learning new interaction dynamics, our approach guides the model's existing motion and interaction priors at inference time. Our Attention-Mass Guidance (AMG) updates the video latents during early denoising to concentrate the target phrase's attention on the object region specified by the input mask. This establishes explicit instance-level grounding without curated interaction videos or parameter updates. However, grounding alone does not ensure a coherent interaction. 

Recent work on improving motion generation in I2V models offers an important insight into facilitating target-directed motion. Choi et al.~\cite{choi2025alg} show that early exposure to high-frequency reference details can anchor the sampling trajectory to the static input and inhibit the formation of coarse motion, and introduce Adaptive Low-Pass Guidance (ALG) to mitigate this effect. Building on this insight, we introduce Blended Low-Pass Guidance (BLG), which adapts ALG to target-directed interaction generation. BLG uses an auxiliary conditioning image that preserves the high-frequency details of the \jh{agent} and target while applying low-pass filtering to the surrounding background. The sharp \jh{agent} and target regions retain their identity cues, whereas the smoothed background can weaken the spatial anchors that can restrict interaction motion. However, relying entirely on the auxiliary-conditioned guidance direction can also introduce unwanted scene changes. BLG therefore blends this direction with the sharp-image-conditioned direction, integrating motion flexibility from the auxiliary condition with scene-grounded action guidance from the original reference image. Together, AMG and BLG ground the requested action in the intended target and facilitate coherent interaction while limiting unrelated background changes. 

\jh{We quantitatively evaluate our training-free framework on Wan 2.2-TI2V-5B \cite{wan2025wanopenadvancedlargescale} using diverse human-object interaction cases.} Without requiring task-specific fine-tuning, our approach achieves substantially higher interaction scores and more stable multi-frame contact than TAViD \cite{kim2025tavid}, while improving scene consistency and visual quality on VBench \cite{huang2023vbench}. Component ablations further verify that AMG and BLG play complementary roles in grounding the intended object and performing the requested action. Our main contributions are summarized as follows:

\begin{itemize}
    \item We propose a training-free framework for target-aware \jh{agent}-object interaction video generation that guides a frozen pretrained I2V model at inference time, outperforming the training-based approach.
    \item We introduce Attention-Mass Guidance (AMG) to establish instance-level target grounding via latent optimization, and Blended Low-Pass Guidance (BLG) to facilitate coherent interaction motion through frequency-selective guidance blending.
    \item Extensive experiments demonstrate that our approach substantially improves sustained target contact and manipulation while maintaining strong temporal consistency and visual quality.
\end{itemize}

\section{Related Work}
\label{sec:relwork}

\noindent \textbf{Target-aware Video Generation.} Prior works \cite{omomo, interdiff, cghoi, chois, himo, xu2024interdreamer, rog, xu2025interactadvancinglargescaleversatile, xu2026intermimicuniversalwholebodycontrol, taheri2023goalgenerating4dwholebody, wu2022sagastochasticwholebodygrasping, he2025syncdiffsynchronizedmotiondiffusion} have explored human-object interaction (HOI) generation through 3D motion synthesis, modeling coordinated human and object movements. However, the limited scale and diversity of available 3D interaction data remain a challenge. This motivates leveraging interaction priors learned from large-scale video datasets, with generated videos providing motion references for downstream 3D synthesis as in \cite{kim2025davidmodelingdynamicaffordance, kim2025tavid}. To guide these interactions, existing video generation methods offer explicit motion control through additional input signals, such as motion vectors~\cite{wang2023videocomposercompositionalvideosynthesis}, object or point trajectories~\cite{wang2024motionctrlunifiedflexiblemotion, geng2025motionpromptingcontrollingvideo, wu2024draganythingmotioncontrolusing, zhang2025toratrajectoryorienteddiffusiontransformer, yin2023dragnuwafinegrainedcontrolvideo, zhang2025flextrajimagetovideogenerationflexible, li2026flashmotionfewstepcontrollablevideo, wang2025levitor3dtrajectoryoriented}, bounding-box constraints~\cite{wang2024boximatorgeneratingrichcontrollable, jain2024peekaboointeractivevideogeneration, trailblazer}, or driving mask sequences~\cite{akkerman2025interdyncontrollableinteractivedynamics}. However, these controls require specifying aspects of the desired motion in advance. Target-aware I2V generation~\cite{kim2025tavid, jin2026matrixmasktrackalignment, li2026mask2iv} instead \jh{infers an agent's interaction with a designated object in video space, without requiring a predefined motion trajectory or a human-specific 3D mesh constraint.} TAViD \cite{kim2025tavid} implements this task by conditioning on a target mask and fine-tuning the model to align a dedicated target token's attention with the specified object. MATRIX \cite{jin2026matrixmasktrackalignment} further studies semantic grounding and its persistence over time, using instance mask tracks to supervise video-to-text and video-to-video attention during fine-tuning. However, these approaches require costly model-specific fine-tuning, and focusing primarily on target localization does not guarantee that the model completes the full interaction sequence.

\noindent \textbf{Motion Generation in Image-to-Video Models.} Generating expressive motion while preserving the reference appearance remains a central challenge in I2V generation~\cite{motioni2v, yariv2025throughthemaskmaskbasedmotiontrajectories}. Previous studies \cite{zhao2024identifyingsolvingconditionalimage, tian2025extrapolatingdecouplingimagetovideogeneration, choi2025alg} report limited motion dynamics and excessive reliance on the conditioning image. To address these issues, existing approaches mitigate limited motion through noise and conditioning adjustments \cite{zhao2024identifyingsolvingconditionalimage} or model parameter extrapolation \cite{tian2025extrapolatingdecouplingimagetovideogeneration}. Most closely related, Choi et al. \cite{choi2025alg} identify early exposure to high-frequency reference details as a source of motion suppression and introduce Adaptive Low-Pass Guidance (ALG) to mitigate it. ALG computes the guidance direction from a low-pass-filtered reference during early denoising, while retaining a sharp-image-conditioned anchor to preserve visual fidelity. We extend ALG to target-aware \jh{agent}-object interactions through selective frequency conditioning---preserving sharp \jh{agent} and target cues while smoothing the background---and blending sharp- and auxiliary-image-conditioned guidance directions. 
\section{Method}
\label{sec:method}

\begin{figure*}[t]
  \centering
  \includegraphics[width=\textwidth]{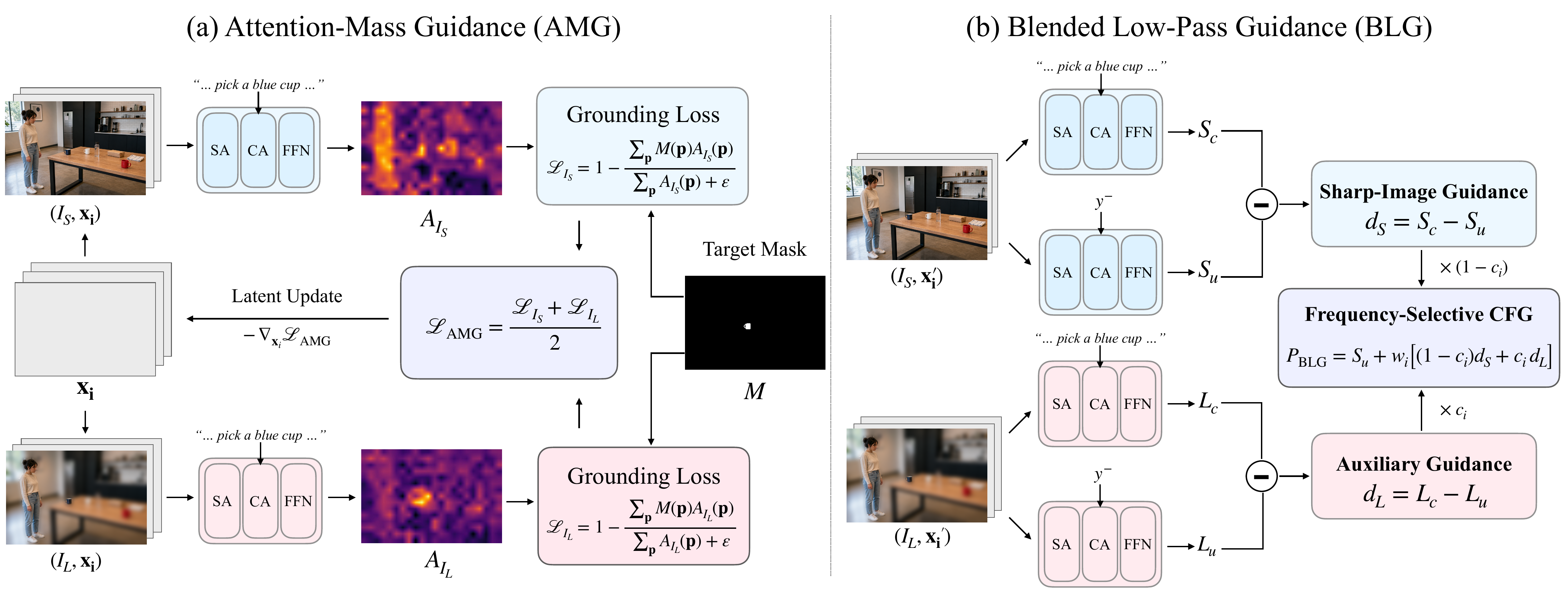}
  \caption{\textbf{Overview of our proposed framework.} Given a sharp reference image $I_S$, we construct a selectively blurred auxiliary image $I_L$ preserving sharp \jh{agent} and target regions. (a) \textbf{Attention-Mass Guidance (AMG)} pairs the shared latent $\mathbf{x}_i$ with each image condition as $(I_S, \mathbf{x}_i)$ and $(I_L, \mathbf{x}_i)$, evaluates cross-attention maps $A_{I_S}$ and $A_{I_L}$ against the target mask $M$, and averages $\mathcal{L}_{I_S}$ and $\mathcal{L}_{I_L}$ into $\mathcal{L}_{\mathrm{AMG}}$ to update $\mathbf{x}_i$ into $\mathbf{x}_i'$. (b) \textbf{Blended Low-Pass Guidance (BLG)} recomputes conditional ($y$) and negative ($y^-$) predictions $(S_c, S_u, L_c, L_u)$ at $(I_S, \mathbf{x}_i')$ and $(I_L, \mathbf{x}_i')$, blending $d_S$ and $d_L$ with coefficient $c_i$ while anchored at $S_u$. Each image condition is VAE-encoded to supply the fixed first latent frame; image encoding is omitted for clarity.}
  \label{fig:fig2}
\end{figure*}

Given a reference image $I_S$, a target mask $M_0$, and an action prompt $y$, our goal is to generate a video in which \jh{an embodied agent} performs the requested interaction with the designated object. We describe our method using Wan 2.2-TI2V-5B \cite{wan2025wanopenadvancedlargescale} as the primary I2V model in this paper. We keep the pretrained I2V model frozen and guide its generation through two complementary components. Attention-Mass Guidance (AMG) grounds the target phrase in the specified object through latent optimization, while Blended Low-Pass Guidance (BLG) blends guidance directions from the original sharp image and a selectively blurred auxiliary image to facilitate interaction motion without distorting the background. An overview of our method is provided as Fig.~\ref{fig:fig2}.

Let $\mathbf{x}_i$ denote the video latent at denoising
step $i$. In Wan 2.2-TI2V-5B, each image condition $I$
is encoded by the VAE and normalized to obtain
$\mathcal{E}(I)$, which supplies the fixed first latent frame. The remaining latent frames are shared across image conditions through $\mathbf{x}_i$.
We denote the resulting model prediction conditioned
on text $y$ by $P_\theta(\mathbf{x}_i,i;I,y)$ and use
$(I,\mathbf{x}_i)$ as shorthand for this input construction.

\subsection{Attention-Mass Guidance}

Despite recent advances, standard I2V models still struggle to associate target object phrases in a given prompt with a specific instance in the reference image. Therefore, simply including an object phrase in the prompt is not enough to reliably identify the intended target in the reference image. \textbf{Attention-Mass Guidance (AMG)} addresses this ambiguity by optimizing the video latent to concentrate target-phrase attention within the specified object region, while keeping the model parameters frozen. AMG first aggregates target-phrase attention into a spatial map, then uses a mask-mass objective to measure the ratio of attention within the target region and optimizes the video latent to increase this ratio.

\noindent\textbf{Target-phrase attention.} We extract cross-attention probabilities from video queries to the text tokens corresponding to the target phrase. For an image condition $I$, we average the cross-attention probabilities over selected layers, video latent frames, and all attention heads, obtaining $\bar a_I(\mathbf p,t)$. We then sum the resulting attention maps over the target-phrase tokens $\mathcal{T}$:

\begin{equation}
A_I(\mathbf{p}) =
\sum_{t \in \mathcal{T}} \bar{a}_I(\mathbf{p},t),
\label{eq:target_attention}
\end{equation}
where $\mathbf{p}$ indexes spatial patches and $t$ indexes text tokens. 

\noindent\textbf{Mask-mass objective.} Inspired by regional energy concentration in T2I layout control \cite{chen2023trainingfreelayoutcontrolcrossattention}, we measure the fraction of target-phrase attention within the designated object region using the spatio-temporally aggregated map $A_I$. Let $M(\mathbf{p})\in[0,1]$ denote the target mask $M_0$ resized to the attention grid using area-based interpolation. We define the mask-mass objective as:
\begin{equation}
    \mathcal{L}_I =
1-
\frac{\sum_{\mathbf{p}} M(\mathbf{p})A_I(\mathbf{p})}
{\sum_{\mathbf{p}} A_I(\mathbf{p})+\varepsilon},
\label{eq:mass_objective}
\end{equation}
where $\varepsilon$ ensures numerical stability. Unlike T2I layout guidance \cite{chen2023trainingfreelayoutcontrolcrossattention, Xie_2023_ICCV} that places newly synthesized objects into static boxes, AMG disambiguates existing scene instances across multiple video frames to route \jh{agent}-object interactions---and jointly grounds both the sharp and auxiliary branches $(I_S, \mathbf{x}_i)$ and $(I_L, \mathbf{x}_i)$ so their guidance directions remain aligned. Crucially, our objective encourages target-phrase attention to concentrate within the designated region without requiring the attention map to reproduce the exact shape of the initial mask $M_0$. It therefore allows attention to vary across video frames, rather than enforcing a fixed spatial pattern. This encourages instance-level grounding without imposing pixel-wise shape constraints during interaction generation. 

\noindent\textbf{Latent optimization.} We minimize this loss with respect to the video latent while keeping the model parameters and conditioning inputs fixed. For a single image condition $I$, we compute the latent gradient $\mathbf{g}=\nabla_{\mathbf{x}}\mathcal{L}_I$, normalize it by its root mean square (RMS), and bound the update relative to the latent norm: 
\begin{equation}
\begin{aligned}
\tilde{\mathbf{u}}
&= \eta \frac{\mathbf{g}}
{\operatorname{RMS}(\mathbf{g})+\varepsilon}, \\
\mathbf{u}
&= \tilde{\mathbf{u}}\,
\min\!\left(
1,\frac{\rho\|\mathbf{x}\|_2}
{\|\tilde{\mathbf{u}}\|_2+\varepsilon}
\right),
\quad
\mathbf{x}\leftarrow\mathbf{x}-\mathbf{u}.
\end{aligned}
\label{eq:latent_update}
\end{equation}
where $\eta$ is the step size and $\rho$ bounds each update relative to the latent norm measured once before AMG optimization at that denoising step.

We perform $K$ optimization iterations at each of the first $N_{\mathrm{AMG}}$ denoising steps, recomputing the attention maps and gradients after each update to obtain the optimized latent $\mathbf{x}_i'$ for the denoising step. When combining AMG with BLG, we average the gradients from the sharp and auxiliary conditions before updating, as detailed in Sec.~\ref{sec:sampling}.

\subsection{Blended Low-Pass Guidance}
\label{sec:blg}

While AMG encourages the model to attend to the intended target, generating the motion needed to approach and interact with it remains a challenge. To facilitate this motion, we build on the finding of Choi et al. \cite{choi2025alg} that high-frequency reference details can constrain coarse motion during early denoising. Their Adaptive Low-Pass Guidance (ALG) relaxes these constraints by computing guidance from a low-pass-filtered reference. Building on this principle, we propose \textbf{Blended Low-Pass Guidance (BLG)}, which combines sharp- and selectively low-pass-conditioned guidance to support target-directed motion while preserving background scene appearance. 

\noindent\textbf{Selective frequency conditioning.} To facilitate the \jh{agent}'s movement toward and interaction with the target, we preserve their high-frequency details and apply low-pass filtering only to the surrounding background. Applying global low-pass filtering across the entire image, as in standard ALG \cite{choi2025alg}, blurs the fine-grained boundaries of both the \jh{agent (\eg, hands or grippers)} and the target object, which can degrade object appearance and hinder precise \jh{manipulation in agent}-object interactions. In contrast, our selective blurring weakens the static spatial anchors of the background that restrict the agent's movement, while keeping the high-frequency appearance cues of the interaction participants (\jh{agent} and object) intact. We therefore construct the auxiliary conditioning image as:

\begin{equation}
    I_L = F\odot I_S+(1-F)\odot\mathcal G_\sigma(I_S),
\end{equation}
where $F\in[0,1]$ is obtained by smoothing the boundaries of a binary \jh{agent}-target mask, $\mathcal{G}_{\sigma}$ denotes Gaussian blur, and $\odot$ denotes element-wise multiplication. This auxiliary image is used only to compute guidance. 

\noindent\textbf{Blending guidance directions.} The auxiliary condition reduces background detail to facilitate \jh{agent}-target motion, but it also removes information that helps preserve the surrounding scene. Relying entirely on this condition can therefore introduce unwanted changes beyond the requested interaction. To limit undesired distortions, while retaining the motion benefits of the auxiliary condition, we blend the guidance derived from the auxiliary image with guidance from the original sharp image. To implement this blending, we first compute the two guidance directions using standard classifier-free guidance \cite{ho2022classifierfreediffusionguidance}. Denoting the model prediction $P_\theta(\mathbf{x}_i', i; I, y)$ at the updated latent $\mathbf{x}_i'$ concisely as $P_i(I, y)$, the conditional and unconditional predictions are 
\begin{equation}
    \begin{aligned}
S_c &= P_i(I_S,y), \quad &
S_u &= P_i(I_S,y^-), \\
L_c &= P_i(I_L,y), \quad &
L_u &= P_i(I_L,y^-),
\end{aligned}
\end{equation}
where $y^-$ denotes the negative text prompt. These predictions yield the sharp- and auxiliary-conditioned guidance directions:
\begin{equation}
d_S = S_c - S_u, \qquad d_L = L_c - L_u.
\label{eq:guidance_directions}
\end{equation}
We then blend these two guidance directions and add the result, scaled by $w_i$, to the sharp-image-conditioned anchor $S_u$:
\begin{equation}
P_{\mathrm{BLG}}
= S_u + w_i\big[(1-c_i)d_S + c_i\,d_L\big],
\label{eq:blg}
\end{equation}
where $w_i$ is the classifier-free guidance scale and $c_i\in[0,1]$ controls the blending ratio at step $i$. Setting $c_i=0$ recovers standard sharp-image guidance, while $c_i=1$ recovers the ALG \cite{choi2025alg} formulation using our auxiliary image. Intermediate values incorporate the auxiliary-conditioned direction without fully replacing the sharp-conditioned response. In practice, we use a blending coefficient $c_i$ that
is recomputed at each denoising step and applied uniformly across spatial locations. We compute
$c_i=\|G\odot r_i\|_2/(\|r_i\|_2+\varepsilon)$, where $r_i=w_i(d_L-d_S)$ and $G$ assigns a weight of $1$ to the dilated \jh{agent}-target region on the latent grid and $\beta=0.1$ elsewhere. The construction of $G$ is detailed in Appendix E.1. We adopt this setting over fixed coefficients because it achieves the highest Interaction Score among the tested configurations. We apply BLG during the first half of denoising to support motion formation, then return to standard sharp-image guidance for the remaining steps. 

Importantly, spatial selectivity in the auxiliary image does not imply that motion guidance is applied only within the \jh{agent}-target mask. The mask determines which appearance cues to preserve when constructing the auxiliary condition. BLG then blends the resulting guidance with sharp-image guidance across the entire scene, aiming to facilitate interaction motion while preserving scene appearance. 

\begin{algorithm}[t]
\caption{Target-aware Generation with AMG and BLG}
\label{alg:amg_blg}
\begin{algorithmic}[1]
\Require Images $I_S, I_L$, target mask $M$, prompts $y, y^-$
\Require Sampling steps $N$, AMG steps $N_{\mathrm{AMG}}$,
         iterations $K$

\State Initialize $\mathbf{x_0}$ using the native I2V procedure

\For{$i = 0,\ldots,N-1$}
    \If{$i < N_{\mathrm{AMG}}$}
        \For{$k = 1,\ldots,K$}
            \State Compute $\mathcal{L}_{I_S}, \mathcal{L}_{I_L}$ at $(I_S, \mathbf{x}_i), (I_L, \mathbf{x}_i)$
            \State $\mathbf{g} \gets
                   \frac{1}{2}\nabla_{\mathbf{x}_i}
                   \big(\mathcal{L}_{I_S}+\mathcal{L}_{I_L}\big)$
            \State Update $\mathbf{x}_i$ using
                   Eq.~\eqref{eq:latent_update}
        \EndFor
    \EndIf

    \State $\mathbf{x}_i' \gets \mathbf{x}_i$; recompute $S_c, S_u$ at $(I_S, \mathbf{x}_i')$
    \State $d_S \gets S_c-S_u$

    \If{$i < N/2$}
        \State Recompute $L_c, L_u$ at $(I_L, \mathbf{x}_i')$
        \State $d_L \gets L_c-L_u$
        \State $P \gets P_{\mathrm{BLG}}$
               using Eq.~\eqref{eq:blg}
    \Else
        \State $P \gets S_u+w_i d_S$
    \EndIf

    \State $\mathbf{x_{i+1}} \gets
           \operatorname{SchedulerStep}(\mathbf{x}_i',P)$
\EndFor

\State $\mathbf{x}_N^{(0)} \gets \mathcal{E}(I_S)$
\State \Return $\operatorname{VAEDecode}(\mathbf{x}_N)$
\end{algorithmic}
\end{algorithm}

\subsection{Target-Aware Sampling} 
\label{sec:sampling}
To generate an interaction with the designated object, target grounding and motion guidance need to work together throughout the relevant sampling stages. Therefore, we bring the two components together by using AMG to refine the latent from which BLG computes its guidance. Specifically, since BLG combines guidance from the sharp and auxiliary images, we apply AMG under both image conditions to encourage target grounding in each branch. If target grounding were applied only to the sharp branch, the auxiliary branch---whose background constraints are relaxed---could drift toward unintended objects, causing a directional mismatch when blending $d_S$ and $d_L$. Jointly grounding both branches helps align the motion-improving auxiliary guidance and the detail-preserving sharp guidance with the same target instance. We therefore evaluate the mask-mass objective in Eq.~\eqref{eq:mass_objective} on the conditioned pairs $(I_S, \mathbf{x}_i)$ and $(I_L, \mathbf{x}_i)$, sharing the current video latent $\mathbf{x}_i$ across both branches. This gives $\mathcal{L}_{I_S}$ and $\mathcal{L}_{I_L}$, which we average to obtain

\begin{equation}
\mathcal{L}_{\mathrm{AMG}}
=
\frac{\mathcal{L}_{I_S}+\mathcal{L}_{I_L}}{2}.
\label{eq:combined_amg}
\end{equation}
We update $\mathbf{x}_i$ using the gradient of $\mathcal{L}_{\mathrm{AMG}}$ via Eq.~\eqref{eq:latent_update} to obtain $\mathbf{x}_i'$. We then recompute the model predictions at $(I_S, \mathbf{x}_i')$ and $(I_L, \mathbf{x}_i')$ and use BLG to advance the denoising step, as summarized in Algorithm~\ref{alg:amg_blg}.
\section{Experiments}

\begin{figure*}[!t]
  \centering
  \includegraphics[
    width=\textwidth,
    height=0.8\textheight,
    keepaspectratio
  ]{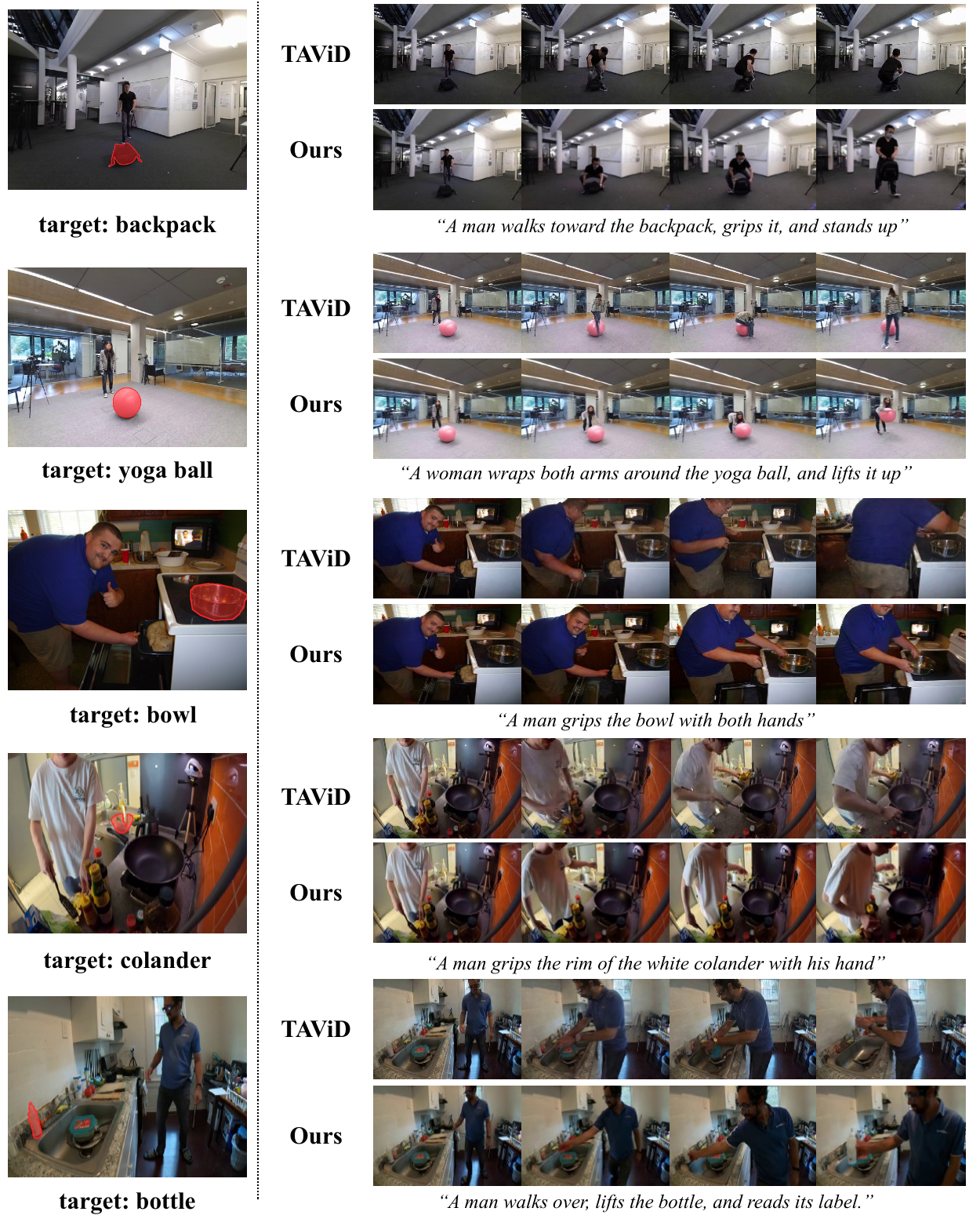}
  \caption{\textbf{Qualitative Results.} The left column shows the reference image with the target mask (red) and target label, and the right columns show generated frames for the given action prompt below. For brevity, the displayed prompts show only the action descriptions; the preceding descriptions of the scene and the person's appearance are omitted. Full prompt examples are provided in the supplementary material.}
  \label{fig:fig3}
\end{figure*}

\subsection{Implementation Details}

\noindent\textbf{Evaluation set.} We quantitatively evaluate our method on 400 human-object interaction cases. We use images from the BEHAVE \cite{bhatnagar22behave}, Ego-Exo4D \cite{egoexo4d}, and COCO \cite{lin2015microsoftcococommonobjects} datasets for evaluation. For each image, we use Claude Opus 5.5 \cite{anthropic2026claudeopus55}, a vision-language model, to select suitable target objects and generate several prompts for each selected target. The resulting evaluation set consists of 132 BEHAVE, 134 Ego-Exo4D, and 134 COCO cases, respectively. Unless otherwise specified, quantitative results are averaged over three random seeds per evaluation case.

\noindent\textbf{Inference settings.} Our primary experiments use Wan 2.2-TI2V-5B \cite{wan2025wanopenadvancedlargescale} with 40 denoising steps. We perform two latent updates per step during the first 10 denoising steps for AMG, while BLG operates during the first half of denoising. Detailed sampling settings, mask construction, and optimization hyperparameters are provided in Appendix A.

\noindent\textbf{Comparison.} We compare our method with TAViD using its publicly released checkpoint based on CogVideoX-5B-I2V \cite{yang2024cogvideox} and its default inference settings. Our comparison focuses on agent-object interaction from a reference image, a target mask, and an action prompt, without any 3D inputs or predefined trajectories. Both TAViD and MATRIX \cite{jin2026matrixmasktrackalignment} support this setting, but MATRIX does not provide publicly available pretrained weights.

\noindent\textbf{Evaluation metrics.} Since our goal is to generate plausible interactions with a designated target, evaluation should assess both the success of the intended interaction and the quality of the resulting video. To assess target interaction, following TAViD \cite{kim2025tavid}, we report Contact
Score for detected hand-target contact and Interaction Score for contact accompanied by target movement, using one-, two-, and three-frame contact criteria. For a fair comparison in Tab.~\ref{tab:main_results}, we evaluate both methods at 41 matched timestamps (see Appendix F). Furthermore, we evaluate video quality using six VBench \cite{huang2023vbench} dimensions: subject consistency (SC), background consistency (BC), dynamic degree (DD), motion smoothness (MS), aesthetic quality (AQ), and imaging quality (IQ).

\begin{table*}[t]
    \centering
    \caption{
       \textbf{Quantitative comparison with TAViD on target-aware interaction and video quality.} Contact/Interaction Scores (1f--3f contact criteria) use 41 matched timestamps; VBench uses each method's full generated video. Best scores in each column are in bold.
    }
    \label{tab:main_results}
    \small
    \setlength{\tabcolsep}{6.5pt}
    \renewcommand{\arraystretch}{1.0}

    \begin{tabular}{l ccc ccc cccccc}
        \toprule
        & \multicolumn{3}{c}{Contact Score}
        & \multicolumn{3}{c}{Interaction Score}
        & \multicolumn{6}{c}{VBench} \\
        \cmidrule(lr){2-4}
        \cmidrule(lr){5-7}
        \cmidrule(lr){8-13}
        Method
        & 1f & 2f & 3f
        & 1f & 2f & 3f
        & SC & BC & DD & MS & AQ & IQ \\
        \midrule
        TAViD~\cite{kim2025tavid}
        & 0.717 & 0.622 & 0.547
        & 0.391 & 0.347 & 0.317
        & 0.948 & 0.936
        & \textbf{0.431} & \textbf{0.993}
        & 0.483 & 0.696 \\
        Ours
        & \textbf{0.741}
        & \textbf{0.688}
        & \textbf{0.627}
        & \textbf{0.559}
        & \textbf{0.520}
        & \textbf{0.469}
        & \textbf{0.954}
        & \textbf{0.939}
        & 0.315 & 0.988
        & \textbf{0.490}
        & \textbf{0.710} \\
        \bottomrule
    \end{tabular}
\end{table*}

\subsection{Results}

\subsubsection{Qualitative Results}
We present a qualitative comparison between TAViD \cite{kim2025tavid} and our framework across diverse scenes and action prompts in Fig.~\ref{fig:fig3}. As shown in the first two examples (backpack and yoga ball), TAViD moves the human toward the designated target through attention alignment, but fails to complete the prompted actions of standing up with the backpack or lifting the yoga ball, showing that grounding alone does not ensure a complete interaction. These examples highlight the gap between reaching the intended object and completing the requested manipulation. In contrast, by combining AMG with BLG's selectively blurred auxiliary guidance, ours completes the full action sequence. In more complicated settings (bowl and colander), TAViD fails to make contact with the designated target, whereas AMG concentrates attention mass within the target mask to guide accurate contact, and BLG's sharp anchor suppresses visual artifacts. Finally, in the bottle example, since TAViD lacks motion guidance to bring the human to the target, the human in its output grasps a wrong adjacent object in the scene and merges it with the target bottle, resulting in noticeable artifacts. In contrast, our joint grounding and blended guidance accurately direct the human to pick up the intended bottle and read its label without object fusion artifacts. \jh{Additional qualitative results, including robot-object and animal-object interactions, are provided in the supplementary material.}

\subsubsection{Quantitative Results}
Tab.~\ref{tab:main_results} compares our training-free method with TAViD~\cite{kim2025tavid}, where all metrics are averaged over three random seeds per case to ensure robustness. Even without task-specific training, our approach achieves a comparable one-frame Contact Score (0.741 vs 0.717), and retains substantially higher performance under multi-frame criteria, improving two- and three-frame Contact Scores from 0.622 and 0.547 to 0.688 and 0.627, respectively. Moreover, our approach substantially improves Interaction Score across all frame requirements, raising the three-frame score from 0.317 to 0.469, indicating more sustained contact accompanied by target movement. On VBench~\cite{huang2023vbench}, our method achieves higher SC, BC, AQ, and IQ with comparable MS. Although our method has a lower dynamic degree (DD), it achieves higher interaction scores and scene consistency. This indicates that greater overall motion does not necessarily translate into more successful target-directed interactions.

\begin{figure}[t]
    \centering
    \includegraphics[width=\linewidth]{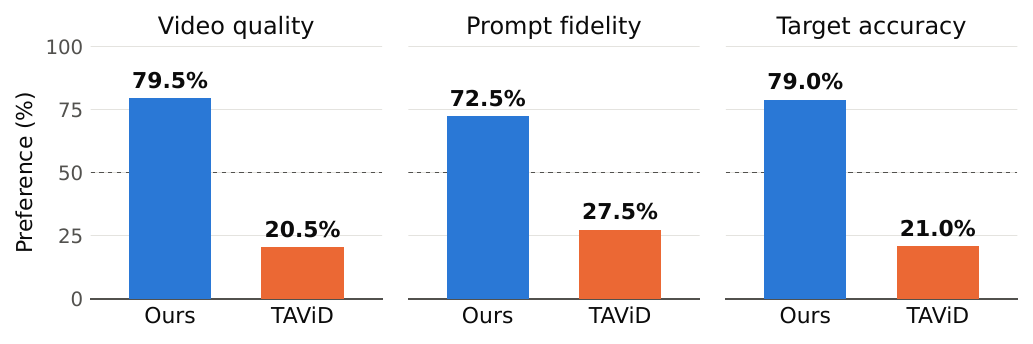}
    \caption{\textbf{User study results.} Human preference rates (\%) comparing our method with TAViD~\cite{kim2025tavid} across Video Quality, Prompt Fidelity, and Target Accuracy. The dashed line indicates the 50\% neutral preference level.}
    \label{fig:user_study}
\end{figure}

\begin{table*}[t]
\centering
\caption{\textbf{Component ablation study of AMG and BLG on Wan 2.2-TI2V-5B.} Combining target grounding (AMG) and blended guidance (BLG) achieves the highest performance across all Contact and Interaction metrics. Best scores in each column are shown in bold.}
\label{tab:component_ablation}
\small
\setlength{\tabcolsep}{6.5pt}
\begin{tabular}{l ccc ccc cccccc}
\toprule
& \multicolumn{3}{c}{Contact Score} & \multicolumn{3}{c}{Interaction Score} & \multicolumn{6}{c}{VBench} \\
\cmidrule(lr){2-4} \cmidrule(lr){5-7} \cmidrule(lr){8-13}
Setting & 1f & 2f & 3f & 1f & 2f & 3f & SC & BC & DD & MS & AQ & IQ \\
\midrule
Baseline & 0.611 & 0.573 & 0.538 & 0.430 & 0.403 & 0.377 & 0.949 & 0.935 & \textbf{0.408} & 0.986 & 0.491 & \textbf{0.717} \\
+BLG only & 0.628 & 0.599 & 0.558 & 0.453 & 0.432 & 0.404 & 0.950 & 0.936 & 0.365 & 0.986 & \textbf{0.493} & \textbf{0.717} \\
+AMG only & 0.741 & 0.695 & 0.665 & 0.583 & 0.545 & 0.518 & 0.953 & \textbf{0.939} & 0.353 & \textbf{0.988} & 0.489 & 0.715 \\
Both (Ours) & \textbf{0.772} & \textbf{0.739} & \textbf{0.706} & \textbf{0.609} & \textbf{0.583} & \textbf{0.560} & \textbf{0.954} & \textbf{0.939} & 0.315 & \textbf{0.988} & 0.490 & 0.710 \\
\bottomrule
\end{tabular}
\end{table*}

\subsubsection{User Study}
Since existing quantitative metrics cannot fully evaluate all aspects of the generated videos, we conduct a user study to assess human preference between TAViD \cite{kim2025tavid} and ours. To ensure a fair evaluation, we randomly sample 20 cases from the videos generated in our main quantitative experiments using a fixed seed. For pairwise comparison, we divide the selected samples into two survey sets of 10 questions each. We then recruit 20 participants and assign 10 participants to evaluate each set. Given the reference image with the target mask and the action prompt, participants are asked to choose which video they prefer across three criteria: (1) Target Accuracy, which checks whether the human interacts with the designated target object; (2) Prompt Fidelity, which evaluates how well the generated motion follows the prompted action; and (3) Video Quality, which measures overall visual realism and temporal consistency. 

As shown in Fig.~\ref{fig:user_study}, participants strongly prefer our method over TAViD across all three criteria, selecting ours in 79.0\% of comparisons for Target Accuracy, 72.5\% for Prompt Fidelity, and 79.5\% for Video Quality. The high preference in Target Accuracy and Prompt Fidelity confirms that combining AMG with BLG not only guides the human to the correct object but also helps complete the described interaction naturally. 

\subsection{Ablation Study}
To investigate the effectiveness of each component in our framework and understand how they work together, we conduct an ablation study in Tab.~\ref{tab:component_ablation}. Unlike Tab.~\ref{tab:main_results}, which uses 41 temporally matched frames, Tab.~\ref{tab:component_ablation} evaluates all
81 generated frames of each variant (see Appendix F). Without either guidance (Baseline), the pretrained model struggles to identify which object to interact with and how to complete the action, achieving only 0.538 in three-frame Contact Score and 0.377 in three-frame Interaction Score. Applying BLG alone brings a modest improvement to 0.558 and 0.404, since relaxing background constraints facilitates interaction motion but cannot direct the human toward the intended object without target grounding. In contrast, applying AMG alone yields a substantial performance jump, raising the three-frame Contact and Interaction Scores to 0.665 and 0.518 by concentrating target-phrase attention within the designated object. Combining both AMG and BLG achieves the best performance across all Contact and Interaction metrics, further pushing the three-frame scores to 0.706 and 0.560.

The benefit of BLG is larger when AMG is enabled. Without AMG, BLG improves the three-frame Contact and Interaction Scores by 0.020 and 0.027, respectively; with AMG, these gains increase to 0.041 and 0.042. This pattern supports our view that relaxing motion constraints is more useful when the intended interaction is grounded in the correct object. Because all variants use the same pretrained model, these improvements demonstrate the contribution of our inference-time guidance. Together, the results motivate combining target grounding with motion guidance rather than relying on either component alone. On VBench, AMG and BLG lower DD while raising SC and BC; since DD reflects the largest optical flow anywhere in the frame (\eg, camera motion), this suggests reduced scene drift, while target motion, required by the Interaction Score, increases.
\section{Conclusion}
We present a training-free framework for target-aware \jh{agent}-object interaction video generation. Rather than relying on task-specific fine-tuning, our approach guides a frozen pretrained I2V model through two complementary mechanisms. AMG identifies the intended object by optimizing early video latents to concentrate target-phrase attention within the designated object region. BLG eases the motion-suppressing constraints of the static reference image by blending guidance from the original image and a background-blurred auxiliary image while retaining a sharp-image-conditioned anchor to preserve scene fidelity. Evaluations demonstrate that guiding a frozen I2V model at inference time can surpass the fine-tuned baseline in sustained contact and manipulation. 

\section*{LLM Usage Statement}

We used Anthropic Claude Opus 5.5 to identify candidate
target objects in evaluation images and generate the
corresponding action prompts. We also used the same tool to assist with implementing our research code. We used Google Gemini and OpenAI Codex for experimental design discussions, literature search, analysis of experimental results, manuscript drafting, revision, and feedback. The example input image in Fig. 2 was generated with Google Gemini for illustration only and is not used in any experiment. The authors are responsible for the scientific claims, experimental results, references, and final manuscript.
{
    \small
    \bibliographystyle{ieeenat_fullname}
    \bibliography{main}
}


\end{document}